\pdfoutput=1
\documentclass[11pt,a4paper]{article}

\usepackage[T1]{fontenc}
\usepackage[utf8]{inputenc}
\usepackage{lmodern}
\usepackage[english]{babel}

\usepackage[margin=2.5cm]{geometry}
\usepackage{amsmath,amssymb,mathtools}
\usepackage{graphicx}
\usepackage{booktabs}
\usepackage{array}
\usepackage{tabularx}
\usepackage{makecell}
\usepackage[round,authoryear]{natbib}
\usepackage[font=small,labelfont=bf,labelsep=period]{caption}
\usepackage{enumitem}
\usepackage{microtype}
\usepackage{xcolor}
\usepackage[hidelinks]{hyperref}
\usepackage{newunicodechar}

\newunicodechar{Δ}{\ensuremath{\Delta}}
\newunicodechar{δ}{\ensuremath{\delta}}
\newunicodechar{Ω}{\ensuremath{\Omega}}
\newunicodechar{ε}{\ensuremath{\varepsilon}}
\newunicodechar{μ}{\ensuremath{\mu}}
\newunicodechar{π}{\ensuremath{\pi}}
\newunicodechar{ρ}{\ensuremath{\rho}}
\newunicodechar{ℕ}{\ensuremath{\mathbb{N}}}
\newunicodechar{→}{\ensuremath{\to}}
\newunicodechar{∀}{\ensuremath{\forall}}
\newunicodechar{∃}{\ensuremath{\exists}}
\newunicodechar{−}{\ensuremath{-}}
\newunicodechar{≈}{\ensuremath{\approx}}
\newunicodechar{≠}{\ensuremath{\neq}}
\newunicodechar{≤}{\ensuremath{\le}}
\newunicodechar{₀}{\ensuremath{_0}}
\newunicodechar{₁}{\ensuremath{_1}}
\newunicodechar{₂}{\ensuremath{_2}}
\newunicodechar{₃}{\ensuremath{_3}}

\setlist{itemsep=2pt,topsep=4pt}
\title{\Large\textbf{What Formal and Natural-Language Representations of Mathematics Share:}\\[4pt]\Large\textbf{A Lean-Verified Analysis through the Lens of}\\[4pt]\Large\textbf{the Platonic Representation Hypothesis}}
\author{Fatih Kutlu\\[2pt]
\small Department of Artificial Intelligence and Robotics, Van Yüzüncü Yıl University, Van, Türkiye\\
\small \texttt{fatihkutlu@yyu.edu.tr}}
\date{}

\begin{document}
\maketitle

\begin{abstract}
\noindent
If two theorems have similar representations in Lean, do their English descriptions also have similar representations? This study examines how far this agreement depends on the names of mathematical constants and on the logical structure of the statements. The analysis uses 8,000 mathlib theorems and five frozen encoders applied to both Lean and English, giving 25 encoder pairs. Linear centered kernel alignment (CKA) measures how closely the two sets of representations agree on which theorems are similar. In the main sample of 4,000 theorems, mean CKA was 0.406 for single observations and 0.636 after a reliability correction based on multiple versions of each theorem (CKA$^{*}$). Hypotheses, criteria and decision rules were fixed before the main analysis. On 1,713 theorems, three interventions could be compared while the English descriptions were held fixed. Replacing non-logical constants with aliases that Lean verified as definitionally equal to the originals reduced CKA$^{*}$ by 0.367 on average; changing a quantifier reduced it by 0.005 and removing a hypothesis by 0.009. Across encoder pairs, the mean relative decrease under alias substitution was 54.2\% (95\% bootstrap interval 52.3--56.0\%). The two structural changes also had little effect on the similarities among Lean representations alone, and encoders trained on Lean or code data did not change this pattern. For these encoders, high linear alignment between Lean and English does not by itself establish sensitivity to changes in logical structure.

\end{abstract}

\section{Introduction}
\label{sec:1}

Mathematics is now written in two languages. Textbooks, papers and code comments are written in natural language. Libraries in proof assistants such as Lean, by contrast, state every proposition with a precision that a machine can check; the formal side of this study consists of Lean 4~\citep{demoura2021} and its mathematics library mathlib~\citep{mathlib2020}. Many of the tools that connect the two languages rely on representational similarity. Semantic search engines developed for mathlib match formal statements and natural-language texts in the same embedding space~\citep{gao2024semantic}. In the evaluation of autoformalization, the similarity of hidden representations is likewise used as a signal of agreement~\citep{lu2024formalalign}.

The reliability of these tools depends on what the similarity they measure is sensitive to. A simple example makes the question concrete. For every natural number $n$, the statement $n + 0 = n$ is true. Replacing $=$ with $\neq$ makes it false while leaving almost all of the notation intact. Giving addition an unfamiliar but definitionally equal alias in Lean preserves the proposition but removes its familiar name. Which change has a greater effect on how similar the theorem appears to other theorems? The answer matters whenever representational similarity is used to assess logical agreement. A representation that builds similarity largely on shared terms may reflect the first change weakly and the second strongly; for a search engine or an autoformalization evaluator, this bears directly on the ability to tell a statement whose logical content has changed from the original. This study modifies the Lean statements, keeps their English descriptions fixed, and measures how closely the similarity patterns of the two languages still agree.

The question also connects to a more general debate in representation learning. The Platonic representation hypothesis holds that the representations of models trained on different data and objectives converge toward a shared statistical model of the world~\citep{huh2024}. The hypothesis has mostly been tested between images and text. There, the scene shared by the two modalities cannot be observed directly, and which content the alignment comes from can only be discussed indirectly~\citep{kutlu2026b}. Mathematics is privileged in this respect. The proposition of a theorem in mathlib is defined exactly by Lean, and whether a statement still expresses the same proposition after it has been changed can be checked at machine level. Formal and natural-language mathematics are therefore a rare experimental setting for decomposing the content of alignment.

Three measurement problems make this setting difficult to exploit. The first is reliability. A single natural-language description is an incomplete and noisy observation of the proposition; the same theorem could have been described in other words and at another level of detail. The situation resembles measuring the temperature of a room with two separate thermometers: the error of each thermometer makes the agreement between the two readings look lower than it is. Raw alignment measures likewise count observation noise as a difference in content and understate the information that the two languages share~\citep{kutlu2026a}.

The second is derivation leakage. Most widely used natural-language sources were generated from the Lean statement by a language model~\citep{gao2024semantic,gao2024herald}. Such a text can copy the variable names and notational choices of the source statement and raise the similarity between the two sides independently of the proposition. The third is the content itself. Current embedding models have been shown to cluster mathematical statements by terminology rather than by equivalence~\citep{ye2026}. How far the alignment between formal statements and natural-language texts is sensitive to terminology and to quantifier, hypothesis and relation structure, however, has not been measured. The effect of controlled changes on cross-model alignment has been studied for natural-language sentences~\citep{wu2026khosla}, but this approach has not been carried over to formal mathematics, where the applied transformation can be checked at machine level.

This study addresses the three problems within a single measurement framework. Its contributions are as follows:

\begin{enumerate}[label=(\roman*)]
\item \textbf{Reliability-corrected measurement.} Alignment is corrected with reliability estimated from multiple independent observations on both sides. Which observations count as independent of one another is defined by an explicit family rule, and the prediction of the measurement model is tested separately on the data. The common bias shared by texts from the same source is also measured separately.
\item \textbf{Controlled leakage design.} Each theorem is translated into natural language independently from two Lean statements that differ only in bound-variable names. Cross-matching separates the trace a text carries from its source statement from the proposition itself. Language-model texts are additionally compared with human-written docstrings.
\item \textbf{Content interventions checked in Lean.} Proposition-preserving transformations (replacing constants with meaningless aliases, reordering hypotheses) and structural changes (conclusion negation, quantifier change, relation change, hypothesis dropping) are generated in Lean and checked according to the type of transformation. For each intervention, the extent to which the change is reflected in the similarity pattern of the formal representations themselves is also measured. This separates alignment that is insensitive to a change from a change that is not reflected in the dominant geometry of the formal representation in the first place.
\item \textbf{Prespecified analysis plan.} Hypotheses, criteria and decision rules were locked after the pilot study and before the main analysis, and were tested on 8,000 mathlib theorems and five frozen encoders. The effect of encoder size was examined in an unplanned, exploratory analysis up to 8 billion parameters.
\end{enumerate}

The main result of this design is the following: reliability correction raises alignment markedly, but the corrected alignment is strongly sensitive to the naming of formal constants and only weakly sensitive to the selected structural changes. The sensitivity of the formal representations to these structural changes within their own space is also low; neither encoders trained on Lean or code data nor the larger models in the unplanned scale analysis changed this pattern. The trace that the source statement leaves in translations is small, whereas the gap between language-model texts and human-written docstrings is larger.

The rest of the paper is organized as follows. Section~\ref{sec:2} reviews related work, Section~\ref{sec:3} describes the measurement framework, and Section~\ref{sec:4} the data and experimental setup. Section~\ref{sec:5} presents the findings; Section~\ref{sec:6} discusses their meaning and limits, and Section~\ref{sec:7} concludes.

\section{Related work}
\label{sec:2}

This study stands at the intersection of four literatures: the measurement of representational alignment, shared representations across languages and formats, the decomposition of the content of alignment, and resources for formal and natural-language mathematics.

\paragraph{Measuring alignment and reliability.}
\citet{huh2024} showed that more capable language and vision models are more aligned with each other under a mutual nearest-neighbor measure. The same work states explicitly that the convergence argument is exact only for bijective observations, and that under lossy observations alignment is bounded by the information the two sides share. \citet{groger2026} found that common measures are inflated by model width and layer choice; when calibrated by permutation, global convergence largely disappears, while local neighborhood agreement persists. On the measurement side, linear CKA~\citep{kornblith2019}, its bias corrections~\citep{murphy2024} and a comprehensive survey of similarity measures~\citep{klabunde2025} are the basic references. \citet{kutlu2026a} treated a single caption as a lossy observation of the scene and decomposed linear CKA into the product of the corrected alignment and the reliability coefficients of the two modalities. In this framework the Spearman--Brown correction is a special case, and it underestimates the gain from averaging when the noise is not proportional to the scene component. The approach has roots in psychometrics: the correction for attenuation~\citep{spearman1904}, the noise ceiling in representational similarity analysis~\citep{nili2014}, and generalizability theory, which splits measurement error into multiple sources~\citep{brennan2001}.

\paragraph{Shared representations across languages and formats.}
\citet{wu2025semantic} showed that in the intermediate layers of language models, synonymous inputs in different languages, arithmetic expressions, code and formal semantic structures are represented close to one another. Their control of lexical overlap by renaming in the formal semantics experiment is a small-scale precursor of the leakage problem in this study. \citet{yuan2026} compared 18 concepts in six formats and found that format dominates the representation while conceptual information concentrates in a low-dimensional subspace; transfer from prose to mathematical notation is markedly more successful than transfer to code. \citet{zhou2026} showed that, without joint training, monolingual models align on parallel sentences far above a shuffled control. These findings suggest that the alignment between Lean and English can also be tested, but this comparison has not been made.

\paragraph{Which features contribute to alignment.}
\citet{wu2026khosla} defined a counterfactual representational similarity analysis in which one model receives the original sentence and the other a sentence modified in a controlled way. In natural-language sentences, changes in logical scope lowered cross-model alignment markedly more than changes in hierarchical syntax, event roles or discourse structure. \citet{gao2026cka} reported that the concept-specific CKA difference is positive, but that the model-level confidence interval includes zero. Both studies show that decomposing content requires controlled intervention and uncertainty estimation. The present study carries the intervention approach over to formal mathematics and, depending on the type of transformation applied, checks definitional equality, proved equivalence or well-typedness in Lean. \citet{kutlu2026b} used the notion of infomorphism from channel theory~\citep{barwise1997} to decompose image--text alignment into content types. This study carries the same question into a domain where content can be checked by machine.

\paragraph{Resources for formal and natural-language mathematics, and evaluation.}
\citet{gao2024semantic} translated mathlib4 statements into natural language with a language model, giving the docstring and related definitions as context, and showed that embedding the formal statement together with the natural-language text improves search. \citet{gao2024herald} built a translation pipeline in Herald that proceeds in dependency order and is refined with expert feedback. \citet{ye2026} showed that even the best off-the-shelf embedding model ranks the equivalent statement first only in a small fraction of cases, and that statements cluster by subfield rather than by equivalence. The same work built the MELD dataset of pairs that are mathematically equivalent but lexically different, in order to separate mathematical equivalence from lexical overlap, and trained new embedding models by treating the natural-language summary, Lean signature, Lean type and rephrasing as different views of the same mathematics. \citet{giessing2026} extracted expert links from mathlib annotations to the Stacks Project; these texts are human-written observations not derived from Lean. For Lean-specific retrieval, the ReProver retriever from the LeanDojo work is used~\citep{yang2023leandojo}. On the evaluation side, \citet{lu2024formalalign} combined, in FormalAlign, the certainty score of the sequence generated by the language model with a similarity score of hidden representations, and reported that the rate of selecting the correct formalization drops markedly when the similarity score is used alone. \citet{mazdarani2026} found that after equivalence-preserving formula transformations even the best model struggles to recognize the theorem. \citet{ranta2026} proposed a grammar-based, multilingual informalization system that uses no language model. Equivalence checking between formal statements~\citep{li2026semanteq} and autoformalization failures caused by rephrasing~\citep{feng2026} point to the same measurement problem. Finally, LeanLFB tested, with Lean-verified pairs, whether formal embeddings can distinguish minimal structure-preserving and structure-breaking transformations within a single format~\citep{kutluleanlfb}.

Table~\ref{tab:1} compares this study with the closest work. Reliability correction, control of derivation leakage and controlled content intervention each appear separately in the literature; among the studies examined, none combines all three in a single measurement and applies them between formal and natural-language mathematics.

\begin{table}[t]
\caption{Comparison with the closest work.}
\label{tab:1}
\centering
\small
\setlength{\tabcolsep}{4pt}
\begin{tabularx}{\textwidth}{@{}>{\raggedright\arraybackslash}p{2.2cm}*{5}{>{\raggedright\arraybackslash}X}@{}}
\toprule
Study & Representations compared & Reliability correction & Derivation leakage control & Content decomposition & Checked intervention\\
\midrule
\citet{ye2026} & Lean--\allowbreak natural language & No & No & Terminology observation & No\\
\citet{giessing2026} & mathlib--\allowbreak Stacks & No & No & No & No\\
\citet{yuan2026} & Prose, code, notation & No & Partial & Concept subspace & No\\
\citet{wu2025semantic} & Languages, code, formal semantics & No & Renaming & No & No\\
\citet{wu2026khosla} & Natural language, cross-model & No & Partial & Counterfactual perturbation & No\\
\citet{kutlu2026a} & Image/\allowbreak video--\allowbreak text & Yes & Non-shared observation rule & No & No\\
This study & Lean--\allowbreak natural language & Yes, multi-source & Cross design for derivation from Lean (bound-variable names) & Yes & Transformations checked in Lean\\
\bottomrule
\end{tabularx}
\end{table}

\section{Measurement framework}
\label{sec:3}

The framework first estimates how closely Lean and English representations agree on which theorems are similar, after correcting for measurement noise. It then examines whether this agreement depends on how the English descriptions were produced. Finally, it changes specific features of the Lean statements to identify which changes have the largest effect on alignment. All encoders remain frozen throughout; no model is trained.

\paragraph{The proposition and its observations.}
Each theorem $t$ has a single proposition defined exactly by Lean. This proposition is observed several times. On the formal side there are several mutually equivalent Lean statements of the proposition: its type, its signature, its full form with notation, its form without notation, and a version with renamed bound variables. On the natural-language side there are descriptions from different sources. The representations that an encoder assigns to the $j$th formal statement and the $k$th natural-language text are written as the sum of a component belonging to the proposition and a deviation specific to that rendering:

\begin{equation}
\begin{aligned}
h_F^{(j)}(t) &= \mu_F(t) + \varepsilon_F^{(j)}(t),\\
h_N^{(k)}(t) &= \mu_N(t) + \varepsilon_N^{(k)}(t).
\end{aligned}
\label{eq:olcum}
\end{equation}

The proposition component μ is the content the theorem carries regardless of the rendering in which it is given. The deviation ε collects what is specific to that rendering: the chosen variable names, notational choices, or the style of the language model that wrote the text. If the deviations are uncorrelated with the proposition components and with each other, the only thing two different observations of the same theorem share is the proposition component.

\paragraph{Measuring alignment.}
The alignment of two representation spaces is measured by how far the pattern of similarity among theorems coincides in the two spaces. If theorems that lie close to each other in the Lean space also lie close in the natural-language space, alignment is high. This agreement is computed with the Hilbert--Schmidt independence criterion (HSIC) with linear kernels and estimated with the unbiased U-statistic~\citep{song2012}. One property of this estimator matters for the rest of the framework: uncorrelated deviations in different observations contribute nothing in expectation to the HSIC between two observations.

\paragraph{Reliability correction.}
$c$ is the mean HSIC over all permitted formal--natural-language observation pairs. $b_F$ is the mean HSIC between two independent formal observations of the same theorem, and $b_N$ the mean HSIC between two independent natural-language observations. Since the only thing two independent observations share is the proposition component, $b_F$ and $b_N$ measure how strongly the proposition is represented on each side. The corrected alignment and the single-observation reliability indices are defined as

\begin{gather}
\mathrm{CKA}^{*} = \frac{c}{\sqrt{b_F\, b_N}}, \label{eq:ckastar}\\
A_F(1) = \sqrt{\frac{b_F}{\overline{\mathrm{HSIC}}(h_F, h_F)}}, \qquad
A_N(1) = \sqrt{\frac{b_N}{\mathrm{HSIC}(h_N, h_N)}}. \label{eq:guvenilirlik}
\end{gather}

Under the assumptions of the measurement model, CKA$^{*}$ estimates the linear alignment between the proposition components of the two sides. A(1) indicates how far a single observation reflects the proposition component; 1 describes a perfect observation and 0 an observation consisting only of noise. Under the measurement model, raw CKA is approximately the product of these three quantities: $\text{raw CKA} \approx \mathrm{CKA}^{*} \times A_F(1) \times A_N(1)$~\citep{kutlu2026a}. Raw CKA therefore conflates two separate things: the alignment of the proposition components and how noisy the individual observations are. The correction aims to separate the two. This interpretation rests on the assumption that, in the observation pairs used, rendering- and source-specific deviations can be separated from the common component. The name, rendering and source family rules defined below restrict the pairings in support of this assumption. Corrected values should therefore be interpreted within the observation families and pairing rules used.

\paragraph{Which observations count as independent.}
The validity of the correction depends on $b_F$ and $b_N$ being computed from genuinely independent observations. Two observations from the same family can carry a common systematic deviation. For example, two translations by the same language model share the same style, and two Lean statements written with the same names share those names. If this common deviation is mistaken for the proposition component, reliability comes out too high and corrected alignment too low. For this reason, $b_F$ is computed only from formal pairs that differ in both name family (original names or renamed) and rendering family (type without notation, signature, form with notation). $b_N$ is likewise computed only from texts from different source families. A similar rule applies to $c$: pairs with a known derivation relation are removed from $c$. A text generated from the Lean type and signature is therefore paired only with the renamed formal statement.

\paragraph{Testing the measurement model.}
The measurement model makes a prediction that can be tested on the data. When $r$ texts from the same family are averaged, the HSIC of the average with itself should decrease as $q(r) = q_0 + a/r + b/r^2$. Here $q_0$ is the value in the limit $r \to \infty$ and is estimated from the cross-HSIC of two different texts from the same family. $a$ and $b$ are then solved from this $q_0$ and from the self-HSIC of a single text ($r = 1$) and of the average of two texts ($r = 2$); the three coefficients are thus determined from three separate quantities. The alignment predicted for the average of three texts is compared with the alignment measured directly with three texts. The test is carried out on theorems that have three texts from the same family (the mathlib\_informal description and two Math2Vec rephrasings). If the difference exceeds the prespecified tolerance of 0.03, the measurement model is judged not to hold on these data.

\paragraph{Source diversity.}
If two texts from the same family carry a common deviation, that deviation cannot be removed by adding more texts from the same family; it decreases only with source diversity. This carries the idea of the facet of measurement in generalizability theory over to alignment. Let $s_1$ and $s_2$ be two sources from the same family and $s_3$ a source from a different family. The redundancy ratio and the Ω derived from it are defined as

\begin{gather}
\rho = \frac{\mathrm{HSIC}(h_{s_1}, h_{s_2})}{\tfrac{1}{2}\big[\mathrm{HSIC}(h_{s_1}, h_{s_3}) + \mathrm{HSIC}(h_{s_2}, h_{s_3})\big]}, \label{eq:rho}\\
\Omega = \rho - 1. \label{eq:omega}
\end{gather}

If two texts from the same family share only the proposition, then $\rho = 1$ and $\Omega = 0$. If $\Omega > 0$, the two also carry a common deviation beyond the proposition. The practical consequence of this is measured separately: the reliability of the average of two texts is computed once with the second text from the same family and once with it from a different family. The difference between the two is the gain from source diversity.

\paragraph{Derivation leakage.}
Leakage is measured by comparing each translation with both its own source statement and the version with different bound-variable names. Each theorem is translated twice: text A is generated from the statement with notation and original names, and text B from the statement with renamed bound variables. The two Lean statements differ only in these names. Leakage is obtained by subtracting the mean dependence of the cross pairs from that of the matched pairs:

\begin{gather}
S = \frac{\bar{H}_{\text{matched}} - \bar{H}_{\text{cross}}}{\sqrt{b_F\, b_N}}, \label{eq:sizinti}\\
\bar{H}_{\text{matched}} = \tfrac{1}{2}\big[\mathrm{HSIC}(h_{\text{orig}}, h_A) + \mathrm{HSIC}(h_{\text{ren}}, h_B)\big], \nonumber\\
\bar{H}_{\text{cross}} = \tfrac{1}{2}\big[\mathrm{HSIC}(h_{\text{orig}}, h_B) + \mathrm{HSIC}(h_{\text{ren}}, h_A)\big]. \nonumber
\end{gather}

Here $h_{\text{orig}}$ and $h_{\text{ren}}$ are the representations of the formal statement with original and renamed bound variables, respectively, and $h_A$ and $h_B$ those of the two translations. The proposition is the same in all four pairings, and the same two texts are used. The only thing that changes is whether a text is paired with its own source statement or with the other statement. If $S > 0$, the texts carry a trace of the names in the source statement. A second comparison contrasts language-model texts with human-written docstrings: the difference between the alignments of the two text types with the same formal statements is brought onto the corrected scale with the same denominator. The primary comparison uses the forms with original names. The secondary comparison uses, as the formal side, the renamed statement, from which neither text was directly derived.

\paragraph{Content interventions checked in Lean.}
The core of content decomposition is to apply a controlled change to the formal statement and observe how alignment changes. The interventions fall into two groups. Proposition-preserving interventions change the appearance of the statement; Lean checks that the changed statement is definitionally equal or provably equivalent to the original. Structural interventions change one logical component of the statement (the conclusion, a quantifier, a relation or a hypothesis) and take their names from the component they change. Table~\ref{tab:2} illustrates each intervention on a simple example; the examples are not taken from the dataset.

\begin{table}[t]
\caption{Interventions and their checks in Lean (schematic examples).}
\label{tab:2}
\small
\setlength{\tabcolsep}{4pt}
\begin{tabularx}{\textwidth}{@{}>{\raggedright\arraybackslash}p{2.3cm}>{\raggedright\arraybackslash}p{1.9cm}>{\raggedright\arraybackslash}p{3.5cm}>{\raggedright\arraybackslash}p{3.5cm}>{\raggedright\arraybackslash}X@{}}
\toprule
Intervention & Type & Original statement & After intervention & Check in Lean\\
\midrule
Renaming & Proposition-preserving & $\forall n : \mathbb{N},\ n + 0 = n$ & $\forall x_1 : \mathbb{N},\ x_1 + 0 = x_1$ & Definitional equality\\
Terminology removal & Proposition-preserving & $\forall n : \mathbb{N},\ n + 0 = n$ & $\forall n : K_1,\ K_2\; n\; 0 = n$ & Definitional equality of aliases to the original constants\\
Hypothesis reordering (negative control) & Proposition-preserving & $\forall a\, b : \mathbb{N},\ 0 < a \to a \le b \to 0 < b$ & $\forall a\, b : \mathbb{N},\ a \le b \to 0 < a \to 0 < b$ & Proof of equivalence of the two statements (\texttt{Iff})\\
Conclusion negation & Structural change & $\forall n : \mathbb{N},\ n + 0 = n$ & $\forall n : \mathbb{N},\ \neg(n + 0 = n)$ & Well-typed proposition; no \texttt{.reducible} definitional equality with the original detected\\
Quantifier change & Structural change & $\forall n : \mathbb{N},\ n + 0 = n$ & $\exists n : \mathbb{N},\ n + 0 = n$ & Same\\
Relation change & Structural change & $\forall n : \mathbb{N},\ n + 0 = n$ & $\forall n : \mathbb{N},\ n + 0 \neq n$ & Same\\
Hypothesis dropping & Structural change & $\forall a\, b : \mathbb{N},\ a \le b \to a < b + 1$ & $\forall a\, b : \mathbb{N},\ a < b + 1$ & Same\\
\bottomrule
\end{tabularx}
\end{table}

Terminology removal is particularly important. Constants such as $\mathbb{N}$ and $+$ are replaced with meaningless aliases such as $K_1, K_2$, and Lean checks that each alias is definitionally equal to the original constant. Aliases are assigned per theorem, in the order in which constants first occur in the statement; the same label may therefore denote different constants in different theorems. Logical constants such as equality, inequality, equivalence, connectives, negation, the existential quantifier, the truth constants and numeral notation are not replaced. The proposition does not change mathematically; what changes are the words that name it. The proportional drop this intervention causes in alignment shows how sensitive alignment is to the joint removal of constant names. What the intervention measures should be kept explicit. Because aliases are reassigned in every theorem, the intervention removes two things together: the familiar names of constants, and the commonality that arises when the same constant appears under the same name in different theorems. Moreover, it affects all non-logical constants in the statement at once, whereas the quantifier intervention targets a single binder. The comparison between interventions therefore compares the total effects of the applied transformations; it does not show how much a single constant name matters relative to a single quantifier.

The scope of the check in Lean depends on the type of intervention. For renaming and terminology removal, definitional equality is checked. For hypothesis reordering, the equivalence of the two statements is established by an \texttt{Iff} proof, which passes Lean's type checker. For conclusion negation, quantifier change, relation change and hypothesis dropping, it is checked that the generated statement is a well-typed proposition; in these four groups, the definitional equality check at \texttt{.reducible} transparency detected no equality between the original and the changed statement. For these four interventions, whether each modified statement is logically equivalent to the original was not established; the interventions are therefore named after the formal component they change. A structural change does not always change the truth value of the proposition: in the quantifier example in Table~\ref{tab:2}, $n + 0 = n$ is true both for all $n$ and for at least one $n$. This intervention changes the quantificational form of the proposition, not its truth value.

An intervention $c$ is applied only to the formal side; the natural-language texts remain as they are. The sensitivity of alignment to $c$ is measured by the drop after the intervention:

\begin{equation}
\Delta_c = \mathrm{CKA}^{*}\big(h_F(t),\, h_N(t)\big) - \mathrm{CKA}^{*}\big(h_F(g_c t),\, h_N(t)\big).
\label{eq:delta}
\end{equation}

Here $g_c t$ denotes the formal statement after intervention $c$. Both terms of the equation are computed with the same theorems, the same natural-language observations and the same pairing rules. Since the changed statements are also generated in three renderings, the CKA$^{*}$ after the intervention is corrected with its own formal reliability estimate $b_F^{(c)}$. A $\Delta_c$ close to zero, however, cannot be interpreted on its own. Two different situations give the same result: either alignment is not sensitive to the component changed by $c$, or this change is not reflected in the similarity pattern of the formal representations in the first place. The two situations are separated by measuring how much change the same intervention produces within the formal space itself:

\begin{equation}
\delta_c = 1 - \frac{\mathrm{HSIC}\big(h_F(t),\, h_F(g_c t)\big)}{\sqrt{b_F\, b_F^{(c)}}}.
\label{eq:duyarlilik}
\end{equation}

The within-format sensitivity $\delta_c$ gives, on a reliability-corrected scale, the extent to which the intervention changes the similarity pattern among theorems in the formal representations. If $\delta_c$ is close to zero, the change is not reflected in this pattern; a small $\Delta_c$ then cannot by itself be interpreted as alignment being insensitive to that component. One caveat is needed: linear CKA and $\delta_c$ rest on the centered inner-product pattern of the representations across theorems. Transformations that leave this pattern unchanged, for example a change that shifts the representations of all theorems in the same direction, rotates the representation space as a whole, or scales it uniformly, are invisible to these measures. A low $\delta_c$ therefore shows that the intervention changes the centered linear similarity pattern among theorems only slightly; it does not show that the encoder does not encode the change at all.

Finally, two summary measures are defined. The terminology share $\pi_{\text{term}} = \Delta_{\text{term}}/\mathrm{CKA}^{*}$ is the proportional drop in CKA$^{*}$ caused by the alias intervention. The structural share $\pi_{\text{struct}} = (\Delta_{\text{quant}} + \Delta_{\text{hyp}})/\mathrm{CKA}^{*}$ is a summary measure based on the sum of the effects of quantifier change and hypothesis dropping. The two shares are not a decomposition of alignment that sums to one; the effect of each intervention is measured separately. The shares are computed separately for each encoder pair and each bootstrap draw, and are estimated on the common set of theorems to which all three interventions could be applied, with a single bootstrap set.

\paragraph{Correlational decomposition.}
As a second route independent of the interventions, content features are extracted from the syntax tree of the Lean statement and divided into five groups: quantifiers, hypotheses, conclusion relation, connectives and object types (presence of the 50 most frequent constants). The representations on both sides are residualized with respect to the subspace spanned by a subset of groups, and CKA$^{*}$ is recomputed. The share explained by a subset is the difference between the original CKA$^{*}$ and the residual CKA$^{*}$. The shares of overlapping groups are allocated by Shapley values over 32 subsets.

\paragraph{Inference and decision rule.}
95\% intervals were computed for all quantities with a theorem-level multiplicity-weighted bootstrap with 1,000 resamples. Since all quantities in an analysis share the same bootstrap weights, intervals for differences and ratios are obtained from the joint distribution. Each alignment value is additionally tested against a null distribution of 200 permutations. An encoder pair qualifies for hypothesis testing if $A_F(1)$ and all $A_N(1)$ values exceed 0.20; this threshold is needed because the correction for a very noisy side would be unstable. Hypothesis quantities are computed by averaging the bootstrap vectors of the eligible pairs row by row. A criterion counts as supported when its 95\% interval lies entirely beyond the threshold in the predicted direction. For unsupported criteria, it is stated separately whether the interval contains the threshold or lies entirely on the other side.

\section{Data and experimental setup}
\label{sec:4}

The experiments were carried out on 8,000 mathlib theorems, five frozen encoders and two models for the within-model analysis. All steps, from data collection to hypothesis decisions, were run in a single notebook that calls the Lean 4.19.0 and mathlib v4.19.0 environment as a subprocess.

\paragraph{Theorems and sample.}
The theorem pool was built from the mathlib\_informal dataset released by the FrenzyMath group for mathlib v4.19.0. The pool contains 134,893 theorems whose Lean type is unchanged across versions and whose Lean type, signature and mathlib\_informal description do not exceed the prespecified length limit (256 tokens with the MiniLM tokenizer). This filter was applied before sampling. A long docstring does not remove a theorem from the pool; only that docstring observation is not used. The main sample consists of 4,000 theorems selected by proportional stratified sampling over mathlib areas. For human-text comparisons, a separate sample of 4,000 theorems with docstrings was added; this setup uses all 4,558 theorems among the 8,000 that have a docstring. Small pilot samples disjoint from the main sample were used only to test the pipeline and to select the translation model.

\paragraph{Observation sources.}
Table~\ref{tab:3} shows the observations collected for each theorem and the family to which each is assigned in the independence rule. Two rephrasing fields (\texttt{nl\_informal} and \texttt{nl\_informal\_2}) were taken from the mathlib views of the Math2Vec dataset; those identical to the mathlib\_informal description were removed, and the same length limit was applied. Since Herald has no theorem-name field, matching was done via the last component of the name and the conclusion expression, and coverage therefore remained at 249 theorems. In total there are 174,129 observations and 165,625 unique text inputs. The data records used are listed in the Data and code availability section.

\begin{table}[t]
\caption{Formal and natural-language observation sources. Counts are for the 8,000 theorems; translations A and B belong to the main sample of 4,000 theorems, and the cross comparison uses the 3,999 theorems that have both translations.}
\label{tab:3}
\centering
\small
\begin{tabularx}{\textwidth}{@{}>{\raggedright\arraybackslash}X>{\raggedright\arraybackslash}p{3.6cm}lr>{\raggedright\arraybackslash}p{3.0cm}@{}}
\toprule
Source & Origin & Family & Theorems & Role\\
\midrule
Lean type and signature & mathlib authors & Formal & 8,000 & Formal observation\\
Forms with and without notation, and renamed statements & Generated and checked in Lean & Formal & 8,000 & Formal observation\\
mathlib\_informal description & Language model, derived from Lean & FrenzyMath & 8,000 & Natural-language observation\\
Math2Vec rephrasings & Language model, from mathlib\_informal & FrenzyMath & 5,379 & Second observation from the same family\\
Docstring & Human & Human & 4,558 & Human text\\
Herald translation & Language model, with dependency context & Herald & 249 & Secondary setup\\
Translations A and B of this study & Claude Sonnet 5.5 & Generation & 3,999 / 4,000 & Leakage design\\
\bottomrule
\end{tabularx}
\end{table}

\paragraph{Lean pipeline.}
Each theorem was processed by a metaprogram running in Lean. The program generates the forms with and without notation and the statement with bound variables renamed to $x_1, x_2, \dots$, then applies and checks the interventions in Table~\ref{tab:2}. In terminology removal, every non-logical constant in the statement is replaced with an alias defined in a temporary environment. Conclusion negation negates the conclusion under all binders; if the conclusion is already a negation, it removes the negation. Relation change covers swapping equality and inequality, swapping the arguments of order, inclusion and divisibility relations, and changing connectives. Hypothesis dropping removes the last hypothesis that is used neither in the conclusion nor in the type of a later binder. Quantifier change turns the quantifier of the first term variable other than type-class instances and propositional arguments from ∀ into ∃, with scope over the rest of the statement. Since the changed statements are also generated in three renderings, alignment after an intervention can also be corrected for reliability. All 8,000 theorems were processed without error, at least three equivalent formal renderings were verified for every theorem, and the aliases covered all non-logical constants in 100\% of the theorems. The prespecified coverage threshold (at least 30\% of theorems and at least 300 theorems) was applied to the five interventions, and all five exceeded it (Table~\ref{tab:4}). The hypothesis-reordering negative control was kept outside this threshold by design; the control could be applied to 2,201 theorems (27.5\%). If an intervention cannot be applied to a theorem, for example because the statement has no hypothesis, that theorem does not enter the analysis of that intervention.

\begin{table}[t]
\caption{Coverage of the interventions checked in Lean (8,000 theorems). The coverage threshold was applied to five interventions; the hypothesis-reordering negative control is outside the threshold.}
\label{tab:4}
\centering
\small
\begin{tabular}{@{}llrr@{}}
\toprule
Intervention & Type & Theorems checked & Share\\
\midrule
Terminology removal & Proposition-preserving & 8,000 & 1.000\\
Hypothesis reordering (negative control) & Proposition-preserving & 2,201 & 0.275\\
Conclusion negation & Structural change & 8,000 & 1.000\\
Quantifier change & Structural change & 7,325 & 0.916\\
Relation change & Structural change & 5,027 & 0.628\\
Hypothesis dropping & Structural change & 4,579 & 0.572\\
\bottomrule
\end{tabular}
\end{table}

\paragraph{Controlled informalization.}
A fidelity threshold was set in advance for translations A and B of the leakage design: at least 90\% of 50 random translations must carry the same logical content as the Lean statement. Two models run locally in the pilot fell below this threshold: Qwen2.5-7B-Instruct produced 30/50 faithful translations, and Qwen3-8B, with a revised prompt, 29/50. Most errors came from misreading mathlib definitions and logical structure. Translation was therefore done with Claude Sonnet 5.5 through the Anthropic API. The model was given neither the theorem name nor the docstring, so that the translation rests only on the Lean statement. The fixed prompt asks for the same logical content to be preserved, specifies how type-class arguments are to be read, forbids any Lean name in the translation, and asks for a single, short statement without explanation. The model writes the statement between tags; text outside the tags is discarded, and the raw response is stored separately. The prompt was revised twice in the pilot: in the first version, 90\% of translations contained backquoted Lean names, and in the second version some responses contained a comment or a second version. Both revisions were recorded in the plan before the analysis plan was locked. Requests were sent with the model identifier \texttt{claude-sonnet-5-5} through the Message Batches interface. Adaptive thinking was left on, and the output limit was set to 4,096 tokens. Since the API does not accept sampling settings for current models, calls were made with default sampling, and all translations were stored together with the model identifier returned by the API in each response. With the final prompt, 49/50 faithful translations were obtained in the pilot and 47/50 in the main sample; the checks were carried out by the author, who is a specialist in mathematics. Of the 8,000 requests in the main sample, 7,999 returned a non-empty translation.

\paragraph{Encoders.}
Each of the five encoders in Table~\ref{tab:5} was used on both the formal and the natural-language side, giving 25 encoder pairs in each setup. The selection covers three types: a retriever trained for Lean, general text embedding models, and a code embedding model. For the within-model comparison, layers 0, 4, …, 28 of two language models were used; in this analysis the Lean statement and the natural-language text pass through the same model. Among the inputs not covered by the length filter, only 4 inputs exceeding the encoder's own length limit were truncated (2 in MiniLM, 2 in BGE).

\begin{table}[t]
\caption{Encoders used.}
\label{tab:5}
\centering
\small
\begin{tabularx}{\textwidth}{@{}l>{\raggedright\arraybackslash}X>{\raggedright\arraybackslash}p{2.3cm}>{\raggedright\arraybackslash}p{3.3cm}@{}}
\toprule
Name & Model & Type & Pooling\\
\midrule
ReProver & LeanDojo Lean 4 retriever, ByT5-small~\citep{yang2023leandojo,xue2022byt5} & Lean specialist & Mean\\
MiniLM & all-MiniLM-L6-v2~\citep{reimers2019,wang2020minilm} & General text & Model's own pooling\\
BGE & bge-base-en-v1.5~\citep{xiao2024cpack} & General text & Model's own pooling\\
Qwen3-Emb & Qwen3-Embedding-0.6B~\citep{zhang2025qwen3} & General text & Model's own pooling\\
Jina-Code & jina-code-embeddings-0.5b~\citep{kryvosheieva2025} & Code & Model's own pooling\\
Qwen2.5 / Qwen2.5-Math & Qwen2.5-1.5B and Qwen2.5-Math-1.5B~\citep{qwen2024,yang2024math} & Within-model analysis & Mean per layer\\
\bottomrule
\end{tabularx}
\end{table}

\paragraph{Setups and experiments.}
Three setups were defined. In the main setup, the natural-language sources are the mathlib\_informal description and translation B of this study ($n = 4{,}000$). The human-text setup uses the docstring and the mathlib\_informal description ($n = 4{,}558$). The Herald setup is secondary ($n = 249$). Six experiments were run on these setups: reliability and corrected alignment with the averaging-curve test (E1), source diversity (E2), derivation leakage and the comparison of language-model and human texts (E3), interventions checked in Lean (E4), correlational decomposition (E5) and the within-model layer profile (E6).

\paragraph{Hypotheses.}
Five hypotheses were written down in advance together with their predictions and decision criteria. A hypothesis counts as supported only when all of its criteria are met.

\begin{itemize}
\item \textbf{H1, reliability.} Since the Lean statement gives the proposition exactly, a single natural-language description was expected to be less reliable than a single Lean statement: $A_N(1) - A_F(1) < 0$ for the same encoder (H1a). The correction was expected to raise alignment: CKA$^{*}$ $-$ raw CKA $> 0$ (H1b).
\item \textbf{H2, source diversity.} Sources from the same family were expected to carry a common deviation beyond the proposition: $\Omega > 0$ for mathlib\_informal and Math2Vec (H2a). Taking the second text from a different family should therefore gain more than taking it from the same family: gain difference $> 0$ (H2b).
\item \textbf{H3, derivation.} Translations should carry a trace of the source statement: $S > 0$ (H3a). Language-model texts should be closer to the formal side than human texts: difference $> 0$ (H3b).
\item \textbf{H4, content.} In the plan, this hypothesis was written as ``more than half of the alignment should come from terminology''. The criterion tested for H4a is that the mean proportional drop in CKA$^{*}$ caused by the alias intervention exceeds 50\%: $\pi_{\text{term}} > 0.5$. The effect of the alias intervention should be larger than that of quantifier change (H4b) and of hypothesis dropping (H4c).
\item \textbf{H5, specialization.} Encoders trained on Lean or code data were expected to carry logical structure better: $\pi_{\text{struct}}(\text{specialist}) - \pi_{\text{struct}}(\text{general}) > 0$.
\end{itemize}

H1, H2 and H5 are tested in the main setup or in the stated comparison, H3b in the human-text setup, and H3a and H4 in the main setup. H1a compares the reliabilities of the same encoder on the two sides and is averaged over the five encoders; H2a and H2b are averaged over the five natural-language encoders. In H5, the specialist group consists of the 6 pairs with ReProver or Jina-Code on the formal side and one of the three general encoders on the natural-language side; the general group consists of the 9 pairs with general encoders on both sides. The H5 difference is the difference between the pair means of the two groups in each bootstrap draw. Per-pair results, the Herald setup, E5 and E6 are secondary and are reported descriptively.

\paragraph{Locking the analysis plan.}
Hypotheses, criteria and decision rules were written into an analysis plan. The plan was fixed after the pilot studies were completed and before the main analysis; SHA-256 digests of the plan file and the analysis code were recorded at the first run on the main data, and it was checked that they did not change in any later run. Pilot data were used only to test the pipeline and the translation model, and changes made in the pilot were recorded in the plan with their justifications. A large language model (Claude, Anthropic) was used in planning the analyses and writing the analysis code; the experiments were run by the author.

\paragraph{Unplanned scale analysis.}
The effect of encoder size was examined in an exploratory analysis added after the plan was locked. The series consists of the 0.6B, 4B and 8B parameter models of the Qwen3-Embedding family~\citep{zhang2025qwen3}. All three models were loaded with 4-bit NF4 quantization to fit on an 8 GB GPU, and the 76,705 texts of the main setup were encoded with the encoding pipeline of the main analysis. To isolate the effect of quantization, the 0.6B model was also included in the series in its half-precision form from the main analysis. Each model encodes both sides. Since E1 and E4 are computed with the same theorems and the same bootstrap draws, the differences between model sizes are computed in each bootstrap draw, and their intervals are taken from the distribution of these differences. The reporting conditions of the analysis were set before the results were seen and independently of their direction: each model must encode all input texts without error, the 0.6B value from the main analysis must be reproduced, and the point estimate of the difference between half precision and 4-bit for the 0.6B model must not exceed 0.05 for CKA$^{*}$, the terminology share or the structural share.

\section{Results}
\label{sec:5}

The results are presented in three steps. First the validity of the measurement and the level of alignment, then the effect of the text sources on the measurement, and finally the content of alignment are examined. The section closes with the unplanned scale analysis and the within-model layer profile.

\paragraph{Validity of the measurement.}
All prespecified quality gates for the Lean pipeline were passed; as stated in Section~\ref{sec:4}, the coverage threshold was applied to the five interventions. In all three setups, the alignment of each of the 25 encoder pairs is significant in the permutation test; in every pair $p = 1/201 \approx 0.005$, the smallest value attainable with 200 permutations. More importantly, the prediction of the measurement model was confirmed on the data. On the 347 theorems that have three texts from the same family (the mathlib\_informal description and two Math2Vec rephrasings), the CKA predicted for the average of three texts deviated from the directly measured value by less than 0.03 in all 25 pairs; the largest absolute difference is 0.0081. This result supports the measurement model's prediction for the averaging curve on the subset where the test could be run; it does not by itself show that the model's assumptions hold for all observation families.

\paragraph{Hypothesis decisions.}
Table~\ref{tab:6} summarizes the decisions on the prespecified criteria. Since the plan counts a hypothesis as supported only when all of its criteria are met, H3 and H4 are supported, and H1, H2 and H5 are not. The reason for each unsupported criterion is discussed separately below.

\begin{table}[t]
\caption{Decisions on the hypothesis criteria. Estimates are averages over the units in the second column: the two sides of the same encoder for H1a, the natural-language encoder for H2, the encoder pair for the other criteria, and the 6 pairs of the specialist group and 9 pairs of the general group for H5. Brackets give the 95\% bootstrap interval.}
\label{tab:6}
\centering
\small
\setlength{\tabcolsep}{4pt}
\begin{tabularx}{\textwidth}{@{}>{\raggedright\arraybackslash}p{6.3cm}>{\raggedright\arraybackslash}p{2.3cm}l>{\raggedright\arraybackslash}X@{}}
\toprule
Criterion & Eligible units & Estimate [95\% interval] & Decision\\
\midrule
H1a: \mbox{$A_N(1) - A_F(1) < 0$} & 5 encoders & 0.048 [0.039, 0.057] & Not supported; interval on the other side of the threshold\\
H1b: \mbox{CKA$^{*}$ $-$ raw CKA $> 0$} & 25 pairs & 0.230 [0.225, 0.236] & Supported\\
H2a: \mbox{$\Omega > 0$} & 5 natural-language encoders & 0.193 [0.103, 0.386] & Supported\\
H2b: \mbox{gain difference $> 0$} & 5 natural-language encoders & 0.023 [$-$0.034, 0.065] & Not supported; interval contains the threshold\\
H3a: \mbox{leakage $> 0$} & 25 pairs & 0.0093 [0.0086, 0.0101] & Supported\\
H3b: \mbox{language model $-$ human $> 0$} & 20 pairs & 0.312 [0.301, 0.322] & Supported\\
H4a: \mbox{$\pi_{\text{term}} > 0.5$} & 25 pairs & 0.542 [0.523, 0.560] & Supported\\
H4b: \mbox{$\Delta_{\text{term}} - \Delta_{\text{quant}} > 0$} & 25 pairs & 0.362 [0.349, 0.376] & Supported\\
H4c: \mbox{$\Delta_{\text{term}} - \Delta_{\text{hyp}} > 0$} & 25 pairs & 0.358 [0.345, 0.372] & Supported\\
H5: \mbox{$\pi_{\text{struct}}(\text{specialist}) - \pi_{\text{struct}}(\text{general}) > 0$} & 6 / 9 pairs & $-$0.060 [$-$0.075, $-$0.049] & Not supported; interval on the other side of the threshold\\
\bottomrule
\end{tabularx}
\end{table}

\paragraph{Reliability: which side is noisier.}
Table~\ref{tab:7} shows how far a single observation reflects the proposition component. Contrary to expectation, in the four general and code encoders a single natural-language text represents the proposition better than a single Lean statement. In Qwen3-Emb, for example, the reliability of the mathlib\_informal description is 0.927 and that of a Lean statement 0.857. The expected direction appears only in ReProver, which was trained for Lean: the mean of the two natural-language sources is 0.446 and the Lean side 0.635. The failure of H1a stems from this reversal; a possible reason is discussed in Section~\ref{sec:6}. The reliability of ReProver on human-written docstrings is only 0.104. Because the low reliability of the docstring representations would make the correction unstable, pairs with ReProver as the natural-language encoder were excluded from hypothesis testing in the human-text setup.

\begin{table}[t]
\caption{Single-observation reliability indices.}
\label{tab:7}
\centering
\small
\begin{tabular}{@{}lccccc@{}}
\toprule
Encoder & \makecell{$A_F(1)$\\main} & \makecell{$A_N(1)$ mathlib\_informal\\main} & \makecell{$A_N(1)$ translation B\\main} & \makecell{$A_F(1)$\\human} & \makecell{$A_N(1)$ docstring\\human}\\
\midrule
ReProver & 0.635 & 0.382 & 0.509 & 0.735 & 0.104\\
MiniLM & 0.700 & 0.895 & 0.845 & 0.726 & 0.821\\
BGE & 0.733 & 0.866 & 0.836 & 0.761 & 0.757\\
Qwen3-Emb & 0.857 & 0.927 & 0.902 & 0.884 & 0.917\\
Jina-Code & 0.831 & 0.945 & 0.885 & 0.863 & 0.870\\
\bottomrule
\end{tabular}
\end{table}

\paragraph{Corrected alignment.}
Once observation noise is removed, the alignment of the two languages rises markedly. In the main setup, single-observation CKA averages 0.406 and CKA$^{*}$ 0.636; the difference, 0.230 [0.225, 0.236], is positive in all pairs (H1b). A common practical route to reducing noise is to average several texts. CKA computed with the average of all renderings and sources is 0.521; averaging closes only about half of the gap opened by noise. Alignment also varies markedly by encoder. In the 16 pairs formed by the four encoders other than ReProver, mean CKA$^{*}$ is 0.756 (0.646--0.882 across pairs). In the five pairs with ReProver on the formal side, the mean is 0.388, the lowest of the five formal encoders. The same picture holds in the other setups: in the human-text setup, single-observation CKA in the 20 eligible pairs rises from 0.453 to 0.676, and in the Herald setup ($n = 249$) from 0.474 to 0.650.

\paragraph{Source diversity.}
In the prespecified comparison, the mathlib\_informal description and the Math2Vec rephrasing come from the same family and the Herald translation from a different family ($n = 165$). The mean of Ω, 0.193 [0.103, 0.386], is above zero, and H2a is supported (Table~\ref{tab:8}). In each of the four encoders other than ReProver, the interval of Ω lies above zero. Math2Vec texts thus share a common deviation beyond the proposition with the mathlib\_informal description from which they were derived. The practical consequence is that it matters which source the second text is taken from. In the same four encoders, taking the second text from a different family raises the reliability of the two texts by 0.039--0.108 more than taking it from the same family, and every interval excludes zero. In ReProver, the difference is negative: $-$0.178 [$-$0.444, 0.026]. ReProver qualified for hypothesis testing because it met the locked eligibility rule and pulled the mean down to 0.023 [$-$0.034, 0.065]; H2b is therefore not supported. ReProver's single-observation reliability on this 165-theorem subset has an interval stretching from 0.491 to 1.049; this encoder's estimates here carry little information.

The same computation was carried out, as an additional comparison outside the hypothesis decisions, for the two translations of this study (translations A and B, $n = 3{,}999$). Here Ω is above zero in all encoders (0.142--0.363). In four encoders, adding the mathlib\_informal description instead of a second translation raises the reliability of the two texts by 0.042--0.062. Two translations by the same language model do not behave like two independent observations.

\begin{table}[t]
\caption{Source diversity. Brackets give the 95\% bootstrap interval.}
\label{tab:8}
\centering
\small
\setlength{\tabcolsep}{4pt}
\begin{tabular}{@{}lcccc@{}}
\toprule
\makecell[l]{Natural-language\\encoder} & \makecell{$\Omega$, mathlib\_informal\\and Math2Vec ($n = 165$)} & \makecell{Gain difference\\($n = 165$)} & \makecell{$\Omega$, translations A and B\\($n = 3{,}999$)} & \makecell{Gain difference\\($n = 3{,}999$)}\\
\midrule
ReProver & \makecell{$-$0.074\\ {[}$-$0.451, 0.795{]}} & \makecell{$-$0.178\\ {[}$-$0.444, 0.026{]}} & \makecell{0.363\\ {[}0.185, 0.545{]}} & \makecell{$-$0.037\\ {[}$-$0.100, 0.019{]}}\\
MiniLM & \makecell{0.383\\ {[}0.290, 0.482{]}} & \makecell{0.108\\ {[}0.083, 0.130{]}} & \makecell{0.232\\ {[}0.221, 0.244{]}} & \makecell{0.058\\ {[}0.055, 0.062{]}}\\
BGE & \makecell{0.381\\ {[}0.275, 0.500{]}} & \makecell{0.100\\ {[}0.072, 0.127{]}} & \makecell{0.259\\ {[}0.243, 0.274{]}} & \makecell{0.062\\ {[}0.057, 0.066{]}}\\
Qwen3-Emb & \makecell{0.122\\ {[}0.077, 0.171{]}} & \makecell{0.039\\ {[}0.021, 0.055{]}} & \makecell{0.142\\ {[}0.133, 0.151{]}} & \makecell{0.042\\ {[}0.039, 0.045{]}}\\
Jina-Code & \makecell{0.154\\ {[}0.108, 0.206{]}} & \makecell{0.047\\ {[}0.029, 0.066{]}} & \makecell{0.196\\ {[}0.187, 0.206{]}} & \makecell{0.059\\ {[}0.057, 0.062{]}}\\
\bottomrule
\end{tabular}
\end{table}

\paragraph{Derivation leakage.}
In the cross design, the proposition and the texts are the same in all four pairings; the two Lean statements differ only in bound-variable names. Even so, a text aligns systematically slightly better with its own source statement than with the other statement. Mean leakage is 0.0093 [0.0086, 0.0101], and the interval lies above zero in 23 of the 25 pairs (H3a). The effect is real but small. Pair values range from 0.0002 to 0.027; the mean is about 1.4\% of the matched CKA$^{*}$ value (0.676). This design measures only the trace left by the bound-variable names changed between the two source statements; the effect of other derivation routes, such as notational choices or the structure of the statement, lies outside this measurement. The measured trace is not large enough to account for the level of alignment.

\paragraph{Language-model texts and human texts.}
The comparison with human texts gives a much larger difference. Relative to the same formal statements, the language-model-generated mathlib\_informal descriptions align on average 0.312 [0.301, 0.322] higher on the corrected scale than human-written docstrings (H3b). The difference is positive in all 20 eligible pairs (0.154--0.475), and in all of them the interval lies above zero. When the renamed statement, from which neither text was directly derived, is used as the formal side, the difference falls to 0.295 and remains positive in all 20 pairs; the difference largely persists after the bound-variable names are changed. In this comparison, however, the style of the texts and the extent to which they cover the proposition change together: docstrings may describe the proposition incompletely or at a different level of detail. How far the difference depends on each of these two factors cannot be separated in this design. In the ineligible pairs with ReProver on the natural-language side, the sign is reversed ($-$0.347); since docstring reliability in these pairs is 0.104, the value is not interpreted.

\begin{figure}[tbp]
\centering
\includegraphics[width=\textwidth]{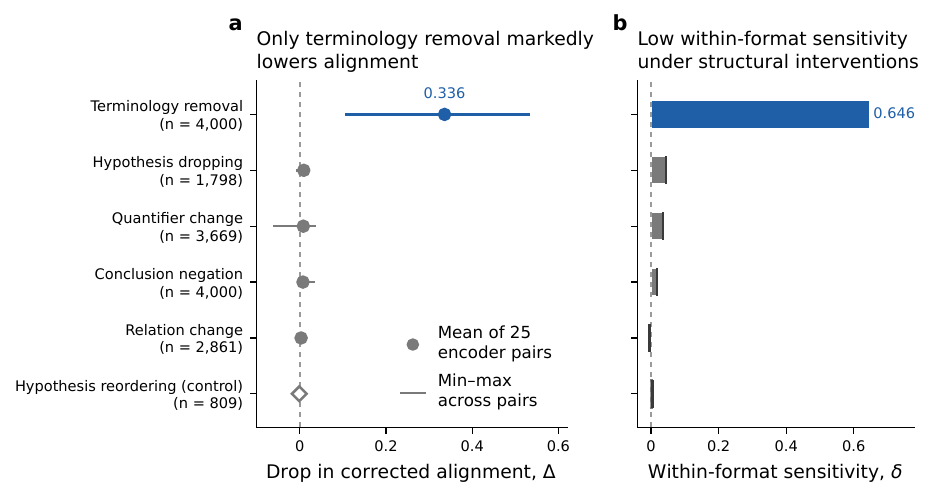}
\caption{Effect of the Lean interventions on alignment (a) and the sensitivity of the formal representations to the same intervention within their own space (b). Main setup, 25 encoder pairs. (a)~Dots show the mean $\Delta$ over the 25 pairs, horizontal lines the smallest and largest values across pairs. (b)~Bars show the mean $\delta$ over the 25 pairs; values close to zero are marked with a short tick at the end of the bar. $n$ is the number of theorems on which the intervention passed the Lean check; the rows therefore rest on different subsets of theorems. Hypothesis reordering is the negative control (open marker, hatched bar).}
\label{fig:1}
\end{figure}

\paragraph{The content of alignment: Lean interventions.}
The main result of the study is in Figure~\ref{fig:1}. The left panel shows the drop in alignment caused by each intervention, and the right panel the extent to which the same intervention changes the similarity pattern among theorems in the formal representations ($\delta$).

Terminology removal does not change the proposition; nevertheless, on the 4,000 theorems to which it was applied, it lowers CKA$^{*}$ by 0.336 on average, and the effect is 0.105 even in the weakest of the 25 pairs. The mean effects of the four structural interventions on their own application sets remain between 0.003 and 0.009 and are negative in some pairs. When statements with a negated conclusion or a changed quantifier are used, the similarity patterns among theorems in the formal and natural-language representations still coincide to almost the same degree. In the proposition-preserving hypothesis-reordering control (809 theorems), the mean drop is $-$0.001 CKA$^{*}$ units; in no pair does the interval lie above zero, in four pairs it lies below zero, and in these pairs the magnitude of the effect does not exceed 0.007. This value offers a point of comparison for the small changes observed under structural interventions.

Figure~\ref{fig:1}b shows how the same interventions affect the similarities among Lean representations alone. When terminology is removed, the similarity pattern of the formal representations changes substantially ($\delta = 0.646$). Under conclusion negation, quantifier change and hypothesis dropping, $\delta$ is only 0.017--0.044, and under relation change $-$0.004. A low $\delta$ shows that these changes alter the centered linear similarity pattern among theorems only slightly. The small effect of structural interventions on alignment is consistent with these changes also being only weakly reflected in the similarity pattern of the formal representation itself. Components that leave the centered inner-product pattern unchanged, for example a shift in the same direction for all theorems, are invisible to both measures (Section~\ref{sec:3}).

To compare the interventions directly, the analysis was restricted to the 1,713 theorems to which all three transformations could be applied. On this subset, the mean drop was 0.367 CKA$^{*}$ units for the alias intervention, 0.005 for quantifier change and 0.009 for hypothesis dropping; the two contrasts were 0.362 and 0.358, respectively, and both are clearly positive (H4b, H4c; Table~\ref{tab:6}). The 0.367 differs from the 0.336 in Figure~\ref{fig:1}a, which is the mean over all 4,000 theorems of the main sample. For each encoder pair, the drop under the alias intervention was divided by that pair's corrected CKA$^{*}$ on the same subset. The mean relative drop was 54.2\% [52.3\%, 56.0\%], exceeding the prespecified threshold of 50\% (H4a). The structural share is only 0.015. Table~\ref{tab:9} gives these shares by formal encoder. A similar intervention pattern was observed on the common set of the setup that includes docstrings ($n = 2{,}951$, 20 eligible pairs): the terminology share is 0.583 (0.501--0.700 across pairs) and the structural share 0.039. Since this setup uses docstrings together with the mathlib\_informal description, the result does not show that human-written texts alone yield the same pattern.

\begin{table}[t]
\caption{Terminology and structural shares by formal encoder (main setup, common set, $n = 1{,}713$; averaged over natural-language encoders).}
\label{tab:9}
\centering
\small
\begin{tabular}{@{}lcc@{}}
\toprule
Formal encoder & Terminology share $\pi_{\text{term}}$ & Structural share $\pi_{\text{struct}}$\\
\midrule
MiniLM & 0.622 & 0.036\\
BGE & 0.567 & 0.044\\
Jina-Code & 0.565 & 0.041\\
Qwen3-Emb & 0.543 & 0.031\\
ReProver & 0.415 & $-$0.078\\
\bottomrule
\end{tabular}
\end{table}

\paragraph{Specialized encoders.}
Encoders trained on Lean or code data were expected to carry logical structure better; this did not happen (H5). The structural share for Jina-Code (0.041), which was trained on code data, fell within the range observed for the general-purpose encoders (0.031--0.044). In ReProver, the structural share is negative ($-$0.078), because in this encoder quantifier change raises alignment instead of lowering it. ReProver is proportionally the least sensitive encoder to the alias intervention (0.415), but it is also the encoder with the lowest alignment; this low sensitivity is not accompanied by a higher sensitivity to structural interventions. The difference between the 6 pairs of the specialist group and the 9 pairs of the general group, $-$0.060 [$-$0.075, $-$0.049], is in the direction opposite to the prediction.

\paragraph{Correlational decomposition.}
This analysis, which is independent of the interventions, gives the same ordering (Table~\ref{tab:10}). In the main setup, the object-type group, that is, which mathematical objects occur in the statement, explains 0.227 of CKA$^{*}$. None of the logical groups exceeds 0.02. Object types also dominate in the human-text setup (0.189). Since the object-type group encodes only the presence of the 50 most frequent constants, this share should not be compared directly with the terminology share from the Lean interventions. The agreement between the two analyses lies in the ordering of the groups: both methods give a pattern in which features related to constants clearly dominate logical features.

\begin{table}[t]
\caption{Shapley shares of the content-feature groups (relative to CKA$^{*}$, averaged over eligible pairs).}
\label{tab:10}
\centering
\small
\begin{tabular}{@{}lcc@{}}
\toprule
Group & Main (25 pairs) & Human (20 pairs)\\
\midrule
Object types & 0.227 & 0.189\\
Quantifiers & 0.017 & 0.008\\
Conclusion relation & 0.013 & 0.017\\
Hypotheses & 0.010 & 0.007\\
Connectives & 0.000 & 0.001\\
\midrule
Total & 0.267 & 0.222\\
\bottomrule
\end{tabular}
\end{table}

\paragraph{Model scale (unplanned, exploratory).}
The encoders considered so far are small models. Whether sensitivity to structural interventions increases in larger models was examined with three sizes of the same family. Since this analysis was not part of the locked plan, its results are descriptive and are not used in the hypothesis tests. All three reporting conditions set before the results were seen were met: all three models encoded every input text without error, the 0.6B value from the main analysis was reproduced exactly in this analysis (difference 0), and the point estimates of the quantization effect remained within the 0.05 limit.

Alignment increases as the model grows. In pairs where the same encoder encodes both sides, CKA$^{*}$ rises from 0.873 at 0.6B to 0.909 at 8B; the difference is 0.037 [0.033, 0.040]. The increase in raw CKA is larger (from 0.682 to 0.787), because single-observation reliability also rises in larger models ($A_F(1)$ from 0.857 to 0.924). The intervention pattern, however, does not change. The terminology share is above one half at every size (0.56--0.62). The structural share shrinks instead of growing: from 0.056 at 0.6B it falls to 0.018 at 4B and 0.020 at 8B, and the difference between 8B and 0.6B is $-$0.036 [$-$0.041, $-$0.031]. Within-format sensitivity to structural interventions remains below 0.06 at all sizes. Sensitivity to conclusion negation and relation change is below 0.01 at 0.6B and rises to about 0.02 at 4B and 8B; this increase is small next to the sensitivity to terminology removal, which lies at 0.60--0.67.

A caveat on quantization is needed. For the 0.6B model, subtracting the 4-bit value from the half-precision value gives a terminology-share difference of $-$0.048 (95\% interval $-$0.055 to $-$0.040). The reporting condition was applied to the point estimate; the interval also covers values whose absolute difference exceeds 0.05. This difference is of the same magnitude as the differences in terminology share across sizes and shows that the terminology share is sensitive to small changes in the representation; small differences in terminology share across sizes are therefore not interpreted. The drop in the structural share and the rise in CKA$^{*}$, by contrast, are several times the quantization effect (0.003 and 0.010, respectively).

\begin{table}[t]
\caption{Alignment and content shares by encoder size (Qwen3-Embedding family; unplanned; main setup, same encoder on both sides). CKA$^{*}$ is computed on 4,000 theorems and the shares on the 1,713 theorems to which all three interventions could be applied; brackets give the 95\% bootstrap interval.}
\label{tab:11}
\centering
\small
\setlength{\tabcolsep}{3.2pt}
\begin{tabular}{@{}llccccccc@{}}
\toprule
Size & Precision & CKA$^{*}$ & \makecell{Raw\\CKA} & $A_F(1)$ & \makecell{Terminology\\share} & \makecell{Structural\\share} & \makecell{$\delta$, terminology\\removal} & \makecell{$\delta$, structural\\interventions}\\
\midrule
0.6B & bf16 & \makecell{0.882\\ {[}0.878, 0.886{]}} & 0.695 & 0.857 & \makecell{0.569\\ {[}0.550, 0.588{]}} & \makecell{0.059\\ {[}0.053, 0.065{]}} & 0.656 & 0.005--0.050\\
0.6B & 4-bit & \makecell{0.873\\ {[}0.868, 0.877{]}} & 0.682 & 0.857 & \makecell{0.617\\ {[}0.598, 0.636{]}} & \makecell{0.056\\ {[}0.051, 0.062{]}} & 0.667 & 0.004--0.046\\
4B & 4-bit & \makecell{0.881\\ {[}0.878, 0.884{]}} & 0.737 & 0.913 & \makecell{0.617\\ {[}0.600, 0.633{]}} & \makecell{0.018\\ {[}0.013, 0.023{]}} & 0.630 & 0.021--0.057\\
8B & 4-bit & \makecell{0.909\\ {[}0.907, 0.912{]}} & 0.787 & 0.924 & \makecell{0.564\\ {[}0.546, 0.582{]}} & \makecell{0.020\\ {[}0.016, 0.024{]}} & 0.596 & 0.021--0.041\\
\bottomrule
\end{tabular}
\end{table}

\begin{figure}[t]
\centering
\includegraphics[width=0.6\textwidth]{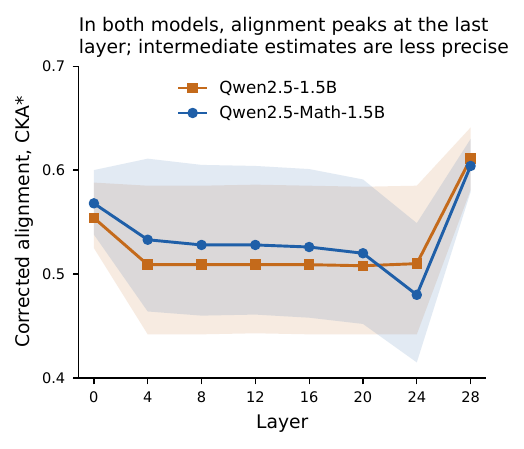}
\caption{Corrected alignment by layer in the analysis where the Lean statement and the natural-language text pass through the same language model (main setup, $n = 4{,}000$ theorems). Shaded bands are 95\% intervals from the theorem-level bootstrap.}
\label{fig:2}
\end{figure}

\paragraph{Within-model layer profile.}
In the final analysis, the Lean statement and the natural-language text were passed through the same language model, and alignment was measured at layers 0, 4, 8, 12, 16, 20, 24 and 28 (Figure~\ref{fig:2}).

In both models, alignment is highest at the last layer (0.611 in Qwen2.5, 0.604 in Qwen2.5-Math); the second-highest value is at the input layer (0.554 and 0.568). In the intermediate layers, values are lower and intervals wider; in Qwen2.5, CKA$^{*}$ is almost constant from layer 4 to layer 24 (0.508--0.510). The intervals of the two models overlap at every layer; no clear difference between the two models was observed in this analysis. In the human-text setup, the within-model reliability estimates fell outside the valid range ($A_N(1) \approx 1.35$ for mathlib\_informal, $\approx 0.07$ for docstrings, CKA$^{*} > 1$); the within-model results of that setup are therefore not interpreted.

\section{Discussion and limitations}
\label{sec:6}

The findings can be summarized as follows: in the encoders examined, the representations of formal and natural-language mathematics are markedly aligned once corrected for observation noise; this alignment is strongly sensitive to the naming of formal constants and only weakly sensitive to the selected structural changes. This section first considers where this result comes from and what it means for the Platonic representation hypothesis, then its consequences for measurement and application, and finally the limits of its validity.

\paragraph{The content to which alignment is sensitive.}
The content of alignment was examined along two independent routes. The Lean interventions ask a causal question about the input: how much does alignment drop when one component of the formal statement is changed in a controlled way? The correlational decomposition, without intervening, asks which content features covary with the similarities among theorems. The assumptions of the two routes differ, but the patterns they give are similar. Alignment is related most strongly to which mathematical objects and concepts occur in the statement. The effects of interventions on the type of quantifier, the hypotheses, the negation of the conclusion and the direction of the relation are small on the same scale. The interventions differ in scope. Alias substitution replaces all non-logical constant names at once and disrupts consistent naming across theorems, whereas a structural intervention changes a single component. Returning to the example in the introduction, turning a conclusion of the form $n + 0 = n$ into the form $n + 0 \neq n$ changes the similarity pattern among theorems, and its agreement across the two languages, very little in these encoders. A similar pattern was observed in the setup that includes docstrings.

\paragraph{What within-format sensitivity shows.}
At first sight this result admits two readings. On the first, the formal representations encode logical structure clearly, but because the natural-language representations do not, the alignment between the two sides remains insensitive to this structure. On the second, logical structure is weak in the dominant geometry of the formal representation as well. Within-format sensitivity δ separates the two readings and supports the second. When terminology is removed, the similarity pattern of the formal representations changes substantially, whereas under structural interventions δ stays below 0.05. If a change is only weakly reflected in the pattern among theorems in the formal representation, a large effect is not to be expected in an alignment measure that quantifies the agreement of such patterns. Nevertheless, δ, like CKA, rests on the centered linear similarity pattern. If an intervention shifts the representations of all theorems in the same direction or rotates the representation space as a whole, this is invisible in δ even if the encoder encodes the change. A low δ therefore shows not that the encoder does not encode the change at all, but that the centered linear similarity pattern among theorems changes only slightly.

From the perspective of the Platonic representation hypothesis, the findings show that it is necessary to ask separately to which content features a high alignment is sensitive. As \citet{huh2024} point out, under lossy observations alignment is bounded by the information the two sides share. Between images and text, the scene shared by the two modalities cannot be observed directly, so a narrow alignment can also be attributed to observations carrying this scene incompletely. The situation here is different. The Lean statement determines the proposition completely, and whether the translations in the main setup preserve the logical content was also checked on 50 samples. The structural changes had little effect even when only the Lean representations were compared. Information loss in the English descriptions therefore cannot fully explain the pattern. An encoder may still capture logical distinctions that have little influence on the overall pattern of similarities among theorems. The weak sensitivity of alignment to logical structure is better explained by the encoders carrying this structure into the dominant linear geometry of their representations only to a limited extent. The content decomposition that \citet{kutlu2026b} proposed for image--text makes it possible to draw this distinction directly when carried over to this domain, where content can be checked by machine.

A caveat is needed here. Linear CKA and δ measure the dominant linear structure of the representation. A structural distinction that lies in a low-variance subspace may not be visible to these two measures. It has been shown in other settings that conceptual information can concentrate in a low-dimensional subspace alongside dominant format information~\citep{yuan2026}. The findings of \citet{groger2026} also recall that global and local alignment measures can give different pictures. The findings therefore show not that structural information is absent from these encoders, but that it does not determine the dominant geometry of the representations. Whether a linear probe can recover these distinctions remains an open question.

\paragraph{What changes with scale and what does not.}
The unplanned scale analysis showed that alignment increases as the model grows. This is consistent with the observation that more capable models are more aligned with each other~\citep{huh2024}. What increases, however, is not the share of logical structure. The structural share did not increase but decreased from 0.6B to larger models. Although within-format sensitivity to conclusion negation and relation change rises slightly in larger models, it remains small next to the sensitivity to terminology. At least in this model family and up to 8 billion parameters, the increase in alignment that comes with growth was not accompanied by an increase in sensitivity to structural interventions. Since the analysis rests on a single family, 4-bit quantization and an unplanned design, this result should be read not as a trend but as an observation showing that the main finding is not specific to small encoders.

\paragraph{Relation to the literature.}
The findings relate directly to three studies summarized in Section~\ref{sec:2}. \citet{ye2026} had shown that off-the-shelf embedding models cluster mathematical statements by subfield rather than by equivalence. The present study measures how a similar tendency is reflected in cross-format alignment, using interventions checked in Lean, and observes a similar sensitivity gap in the similarity pattern of the formal representation itself. \citet{lu2024formalalign} had reported that the similarity score of hidden states alone discriminates autoformalization agreement poorly, and used this score together with a certainty score. That statements with a negated conclusion or a changed quantifier change alignment very little points to a possible cause of this weakness. \citet{wu2026khosla}, in turn, had found that changes in logical scope markedly lower cross-model alignment in natural-language sentences; here, the effect of conclusion negation is very small. Since the two studies were carried out in different domains, with different models and a different intervention design, this difference should not be counted as a direct contradiction. Whether changes related to logical scope are encoded more weakly in formal mathematics than in natural language is nevertheless worth testing separately.

\paragraph{Implications for measurement.}
The findings have four practical consequences for studies that measure representational alignment. First, under the measurement model, comparisons made without reliability correction both understate alignment and present differences in reliability as differences in alignment. Raw CKA lies on average 0.23 below the corrected value, and averaging observations closes only half of this gap. In the scale analysis, the increase in raw CKA from 0.6B to 8B is about three times the increase in corrected alignment; the difference comes from the single observations of larger models being more reliable. Inferences about convergence with scale should separate these two effects.

Second, reliability is a relative notion: it depends on which observations count as interchangeable measurements of the same proposition. In the language of generalizability theory, the ``true score'' is determined by the definition of this universe of observations~\citep{brennan2001}. In this study, the proposition component on the formal side was defined as the content that is robust to renaming and to the removal of notation. If general text encoders see statements that have undergone these transformations as superficially very different strings, the reliability of a single Lean statement comes out low; this is a possible explanation for H1a coming out in the opposite direction. The same relativity appears on the natural-language side. In the general encoders, the reliability of the mathlib\_informal description was estimated at 0.87--0.95 when its out-of-family partner was the translation of this study, and at 0.71--0.78 when it was the human-written docstring. When reporting reliability, the universe of observations should therefore be stated explicitly.

Third, texts from the same source cannot be counted as independent observations. Ω is above zero both in the prespecified comparison and for two translations by the same generating model. When preparing evaluation data, collecting texts from different sources is more informative than obtaining several translations from the same language model. The failure of H2b results from the locked eligibility rule including ReProver in the decision and is reported as it stands; the positive gains in the other four encoders and in the additional large-sample comparison are descriptive, not confirmatory, evidence.

Fourth, in the controlled design derivation leakage is small, but the difference between language-model texts and human texts is large. Evaluations based on natural-language descriptions generated by language models may overstate the alignment of human-written mathematical text with the formal side. How much of this difference comes from style and how much from docstrings describing the proposition incompletely or at a different level of detail cannot be separated in this design.

\paragraph{Implications for application.}
Semantic search engines for mathlib~\citep{gao2024semantic} and autoformalization evaluators based on hidden representations~\citep{lu2024formalalign} use encoder similarities of this kind. This study did not directly measure the similarity of individual statement pairs or the ranking of a search system; the findings concern the similarity pattern among theorems. Even so, the weak sensitivity of this pattern to conclusion negation and quantifier change indicates that this limit of the measurement should be kept in mind when inferring logical agreement from global representational similarity. The Lean transformations in this study (conclusion negation, quantifier change, hypothesis dropping) generate hard-negative candidates for search and autoformalization evaluation. For a candidate to be usable for this purpose, its logical non-equivalence to the original statement must be shown separately; as the quantifier example shows, a well-typed structural change cannot by itself count as a hard negative. With candidates whose non-equivalence has been shown, this possible weakness can be tested directly; using the same negatives in training is also a natural route toward structure-sensitive encoders, but this has not been tested. LeanLFB asks about a similar insensitivity within a single format~\citep{kutluleanlfb}. The within-format sensitivity measure proposed here shows, on a reliability-corrected scale, how this insensitivity is reflected in cross-format alignment.

\paragraph{Limitations.}
The results are limited in four respects. The first concerns the encoders and the measure. The encoders in the main analysis are small (at most 0.6 billion parameters for the embedding models, 1.5 billion in the within-model analysis), frozen, and tested only with English text. Although the scale analysis extends to 8 billion parameters, it consists of three sizes of a single family and was carried out with 4-bit quantization. Alignment was measured only with linear CKA; fine-tuned encoders or local and nonlinear measures may give a different picture. In the within-model analysis, the almost constant profile in the middle layers may be related to massive activations that can dominate mean-pooled representations~\citep{sun2024}; this possibility was not tested. In the human-text setup, the within-model reliability estimates fell outside the valid range.

The second concerns the interventions and samples. It was checked that the statements generated by structural interventions are well-typed propositions and were not found definitionally equal to the original statement under the \texttt{.reducible} check; their logical non-equivalence was not proved separately. As in the quantifier example, a structural change may preserve the truth value of the proposition. Because aliases are reassigned in every theorem, the alias intervention removes familiar names and the commonality of constants across theorems together; a consistent mapping in which each constant receives the same alias in all theorems could separate these two effects, but this condition was not tested. The hypothesis-reordering negative control could be applied to only 27.5\% of the theorems. Since each intervention is used only on the theorems to which it could be applied, the means in Figure~\ref{fig:1} come from different subsets of theorems. The H4 decisions were therefore made on the common set to which all three interventions could be applied. Since Herald coverage remained at 249 theorems and the source-diversity comparison at 165 theorems, the intervals of these analyses are wide.

The third concerns the text sources. The translations were produced with a single generating model and default sampling; all translations were therefore stored together with their raw responses. The fidelity check was carried out on 50 samples by a single specialist, the author. The 95\% Wilson interval of the 47/50 rate in the main check is 0.838--0.979, so the true fidelity rate may also lie slightly below the 90\% threshold. Since the docstring was used as context in generating the mathlib\_informal descriptions~\citep{gao2024semantic}, the two sources in the human-text setup may not be fully independent. Likewise, mathlib\_informal and Herald come from the translation pipelines of the same research group. If the deviations of the two sources are correlated, this cross-family common component inflates the HSIC values in the denominator of $\rho$, and Ω is underestimated; in that case the H2a result is a conservative estimate. The Math2Vec rephrasings were also generated automatically; according to the dataset card, a language-model judge found about 85.84\% of the rephrasings equivalent to the original text. This rate is given for the released dataset as a whole. The interpretation of the source-diversity comparison rests on the rephrasings largely preserving the propositional content.

The last concerns pre-training and registration. Pre-training data of the encoders that include mathlib and its descriptions may affect the absolute levels of alignment. Since the interventions, by contrast, generate new strings not seen in pre-training, the intervention comparisons are expected to be less affected by this. The analysis plan and code were locked with SHA-256 digests after the pilot and before the main analysis, but were not pre-registered in a public registry.

\section{Conclusion}
\label{sec:7}

This study examined the representational alignment between Lean statements and English mathematical texts with reliability correction, controlled translation matching and interventions checked in Lean, within a prespecified analysis plan. In the main setup, linear CKA, which averages 0.406 from single observations, was estimated at 0.636 under the measurement model and observation families used; averaging observations closes only about half of this gap. On the common theorem set of the three interventions, replacing formal constants with definitionally equal aliases lowered corrected alignment by 0.367 on average, which corresponds to a mean proportional drop of 54.2\% per encoder pair. On the same theorems, the effects of quantifier change and hypothesis dropping remained at 0.005 and 0.009. The within-format comparison showed that these structural interventions are also only weakly reflected in the linear similarity pattern among theorems in the formal representations. In encoders trained on Lean or code data, the effect of structural interventions did not grow; in the unplanned scale analysis, the alignment that increases with model size was likewise not accompanied by an increase in structural sensitivity.

In controlled translation matching, bound-variable names left a small source trace. The alignment gap between mathlib\_informal descriptions and human-written docstrings, by contrast, persisted after the bound-variable names on the formal side were changed. The findings indicate that interpreting the global alignment between Lean and English text representations requires examining interventions on formal constant names and on logical structure together. High alignment indicates that the two sets of representations agree on which theorems are similar. It does not by itself indicate sensitivity to changes in logical structure, and it does not establish that a particular English translation preserves the logical content of its Lean source.

Three directions stand out for future work. The first is applying the same framework to models from other families and of larger size, to fine-tuned encoders, and to local or nonlinear alignment measures. The second is testing, with the same criteria, structure-sensitive encoders trained with hard negatives whose non-equivalence to the original statement has been shown in Lean. The third is adding natural-language sources independent of language models to the family structure; expert links from mathlib to the Stacks Project~\citep{giessing2026} and grammar-based translations~\citep{ranta2026} can be used in this direction. The proposed measurement framework can also be used to ask, in other domains whose content can be checked by machine, to which content alignment is sensitive.

\section*{Data and code availability}

The theorem and text sources used in this study are publicly available (Section~\ref{sec:4}). The data were taken from the following Hugging Face records: \texttt{FrenzyMath/mathlib\_informal\_v4.19.0} (theorem pool and mathlib\_informal descriptions), \texttt{uw-math-ai/Math2Vec-embedding-dataset} (mathlib views; fields \texttt{nl\_informal} and \texttt{nl\_informal\_2}) and \texttt{FrenzyMath/Herald\_statements} (Herald translations). The revision identifiers of these records, the complete project notebook (Lean pipeline, controlled translation, encoding and analyses) with the outputs of the reported run, the locked analysis plan with its SHA-256 digests, the generated translations with their raw model responses, the fidelity audits and all analysis outputs are available at \url{https://github.com/fatihkutlu/lean-english-alignment} and archived on Zenodo (\href{https://doi.org/10.5281/zenodo.25398738}{doi:10.5281/zenodo.25398738}). The repository also contains scripts that check the lock and reproduce the tables and figures of this paper from the released outputs.

\section*{Declaration of generative AI use}

In preparing this work, the author used Claude (Anthropic) to draft and revise the text and to improve its language and readability. As stated in Section~\ref{sec:4}, the natural-language translations in the leakage design were generated with Claude Sonnet 5.5, and Claude was also used in planning the analyses and preparing the analysis code. After using this tool, the author reviewed and edited the content as needed and takes full responsibility for the content of the paper.

\bibliography{references}

\begin{thebibliography}{39}
\providecommand{\natexlab}[1]{#1}
\providecommand{\url}[1]{\texttt{#1}}
\expandafter\ifx\csname urlstyle\endcsname\relax
  \providecommand{\doi}[1]{doi: #1}\else
  \providecommand{\doi}{doi: \begingroup \urlstyle{rm}\Url}\fi

\bibitem[Barwise and Seligman(1997)]{barwise1997}
Jon Barwise and Jerry Seligman.
\newblock \emph{Information Flow: The Logic of Distributed Systems}.
\newblock Cambridge University Press, Cambridge, 1997.
\newblock \doi{10.1017/CBO9780511895968}.

\bibitem[Brennan(2001)]{brennan2001}
Robert~L. Brennan.
\newblock \emph{Generalizability Theory}.
\newblock Springer, New York, 2001.
\newblock \doi{10.1007/978-1-4757-3456-0}.

\bibitem[de~Moura and Ullrich(2021)]{demoura2021}
Leonardo de~Moura and Sebastian Ullrich.
\newblock The {L}ean 4 theorem prover and programming language.
\newblock In \emph{Automated Deduction -- {CADE} 28}, volume 12699 of
  \emph{Lecture Notes in Computer Science}, pages 625--635. Springer, 2021.
\newblock \doi{10.1007/978-3-030-79876-5_37}.

\bibitem[Feng et~al.(2026)Feng, Lou, and Sharma]{feng2026}
William Feng, Ethan Lou, and Aryan Sharma.
\newblock Characterizing paraphrase-induced failures in {L}ean 4
  autoformalization.
\newblock arXiv:2604.23135, 2026.

\bibitem[Gao et~al.(2024)Gao, Ju, Jiang, Qin, and Dong]{gao2024semantic}
Guoxiong Gao, Haocheng Ju, Jiedong Jiang, Zihan Qin, and Bin Dong.
\newblock A semantic search engine for {M}athlib4.
\newblock In \emph{Findings of the Association for Computational Linguistics:
  {EMNLP} 2024}, pages 8001--8013, 2024.
\newblock \doi{10.18653/v1/2024.findings-emnlp.470}.

\bibitem[Gao et~al.(2025)Gao, Wang, Jiang, Gao, Qin, Xu, and
  Dong]{gao2024herald}
Guoxiong Gao, Yutong Wang, Jiedong Jiang, Qi~Gao, Zihan Qin, Tianyi Xu, and Bin
  Dong.
\newblock Herald: A natural language annotated {L}ean 4 dataset.
\newblock In \emph{International Conference on Learning Representations}, 2025.

\bibitem[Gao(2026)]{gao2026cka}
Xueping Gao.
\newblock Contrastive-difference {CKA} reveals concept-specific structural
  alignment across language model architectures.
\newblock In \emph{Asian Conference on Machine Learning}, 2026.

\bibitem[Gie{\ss}ing et~al.(2026)Gie{\ss}ing, Satpute, Rahkooy, Greiner-Petter,
  and Schubotz]{giessing2026}
Noah Gie{\ss}ing, Ankit Satpute, Hamid Rahkooy, Andr{\'e} Greiner-Petter, and
  Moritz Schubotz.
\newblock Formal-informal mathematical alignment through and beyond human
  annotations.
\newblock In \emph{Proceedings of the 35th {ACM} International Conference on
  Information and Knowledge Management}, pages 7134--7138, 2026.
\newblock \doi{10.1145/3799682.3839951}.

\bibitem[Gr{\"o}ger et~al.(2026)Gr{\"o}ger, Wen, and Brbi{\'c}]{groger2026}
Fabian Gr{\"o}ger, Shuo Wen, and Maria Brbi{\'c}.
\newblock Revisiting the {P}latonic representation hypothesis: An
  {A}ristotelian view.
\newblock In \emph{Proceedings of the 43rd International Conference on Machine
  Learning}, volume 306 of \emph{Proceedings of Machine Learning Research},
  pages 36724--36766, 2026.

\bibitem[Huh et~al.(2024)Huh, Cheung, Wang, and Isola]{huh2024}
Minyoung Huh, Brian Cheung, Tongzhou Wang, and Phillip Isola.
\newblock Position: The {P}latonic representation hypothesis.
\newblock In \emph{Proceedings of the 41st International Conference on Machine
  Learning}, volume 235 of \emph{Proceedings of Machine Learning Research},
  2024.

\bibitem[Klabunde et~al.(2025)Klabunde, Schumacher, Strohmaier, and
  Lemmerich]{klabunde2025}
Max Klabunde, Tobias Schumacher, Markus Strohmaier, and Florian Lemmerich.
\newblock Similarity of neural network models: A survey of functional and
  representational measures.
\newblock \emph{ACM Computing Surveys}, 57\penalty0 (9):\penalty0
  242:1--242:52, 2025.
\newblock \doi{10.1145/3728458}.

\bibitem[Kornblith et~al.(2019)Kornblith, Norouzi, Lee, and
  Hinton]{kornblith2019}
Simon Kornblith, Mohammad Norouzi, Honglak Lee, and Geoffrey Hinton.
\newblock Similarity of neural network representations revisited.
\newblock In \emph{Proceedings of the 36th International Conference on Machine
  Learning}, volume~97 of \emph{Proceedings of Machine Learning Research},
  pages 3519--3529, 2019.

\bibitem[Kryvosheieva et~al.(2025)Kryvosheieva, Sturua, G{\"u}nther, Martens,
  and Xiao]{kryvosheieva2025}
Daria Kryvosheieva, Saba Sturua, Michael G{\"u}nther, Scott Martens, and Han
  Xiao.
\newblock Efficient code embeddings from code generation models.
\newblock In \emph{NeurIPS 2025 Workshop on Deep Learning for Code}, 2025.

\bibitem[Kutlu(2026{\natexlab{a}})]{kutlu2026a}
Fatih Kutlu.
\newblock {P}latonic representations under lossy observations:
  Reliability-corrected estimation of cross-modal alignment.
\newblock arXiv:2611.37526, 2026{\natexlab{a}}.

\bibitem[Kutlu(2026{\natexlab{b}})]{kutlu2026b}
Fatih Kutlu.
\newblock What do converging representations share? {A} channel-theoretic
  content decomposition of cross-modal alignment.
\newblock arXiv:2612.08354, 2026{\natexlab{b}}.

\bibitem[Kutlu(under review)]{kutluleanlfb}
Fatih Kutlu.
\newblock Local logical faithfulness of language model embeddings in formal
  mathematics: A {L}ean-verified benchmark, under review.

\bibitem[Li et~al.(2026)Li, Ammanamanchi, Bhat, Jamdar, Lin, and
  Biderman]{li2026semanteq}
Xinrui Li, Pawan~Sasanka Ammanamanchi, Siddharth Bhat, Rianna Jamdar, Yongxi
  Lin, and Stella Biderman.
\newblock {SemantEq}: Faithful bidirectional equivalence of formal statements.
\newblock arXiv:2610.32919, 2026.

\bibitem[Lu et~al.(2025)Lu, Wan, Huang, Xiong, Liu, and Guo]{lu2024formalalign}
Jianqiao Lu, Yingjia Wan, Yinya Huang, Jing Xiong, Zhengying Liu, and Zhijiang
  Guo.
\newblock {FormalAlign}: Automated alignment evaluation for autoformalization.
\newblock In \emph{The Thirteenth International Conference on Learning
  Representations (ICLR 2025)}, 2025.

\bibitem[Mazdarani and Toxtli(2026)]{mazdarani2026}
Fateme Mazdarani and Carlos Toxtli.
\newblock {TREAT}: Evaluating access to formal knowledge across equivalent
  mathematical representations.
\newblock In \emph{28th International Symposium on Symbolic and Numeric
  Algorithms for Scientific Computing ({SYNASC})}, 2026.

\bibitem[Murphy et~al.(2024)Murphy, Zylberberg, and Fyshe]{murphy2024}
Alex Murphy, Joel Zylberberg, and Alona Fyshe.
\newblock Correcting biased centered kernel alignment measures in biological
  and artificial neural networks.
\newblock In \emph{ICLR 2024 Workshop on Representational Alignment}, 2024.

\bibitem[Nili et~al.(2014)Nili, Wingfield, Walther, Su, Marslen-Wilson, and
  Kriegeskorte]{nili2014}
Hamed Nili, Cai Wingfield, Alexander Walther, Li~Su, William Marslen-Wilson,
  and Nikolaus Kriegeskorte.
\newblock A toolbox for representational similarity analysis.
\newblock \emph{PLoS Computational Biology}, 10\penalty0 (4):\penalty0
  e1003553, 2014.
\newblock \doi{10.1371/journal.pcbi.1003553}.

\bibitem[{Qwen Team}(2024)]{qwen2024}
{Qwen Team}.
\newblock {Qwen2.5} technical report.
\newblock arXiv:2412.15115, 2024.

\bibitem[Ranta(2026)]{ranta2026}
Aarne Ranta.
\newblock Symbolic informalization: Fluent, productive, multilingual.
\newblock arXiv:2606.16893, 2026.

\bibitem[Reimers and Gurevych(2019)]{reimers2019}
Nils Reimers and Iryna Gurevych.
\newblock {Sentence-BERT}: Sentence embeddings using {S}iamese {BERT}-networks.
\newblock In \emph{Proceedings of the 2019 Conference on Empirical Methods in
  Natural Language Processing and the 9th International Joint Conference on
  Natural Language Processing}, pages 3982--3992, 2019.
\newblock \doi{10.18653/v1/D19-1410}.

\bibitem[Song et~al.(2012)Song, Smola, Gretton, Bedo, and Borgwardt]{song2012}
Le~Song, Alex Smola, Arthur Gretton, Justin Bedo, and Karsten Borgwardt.
\newblock Feature selection via dependence maximization.
\newblock \emph{Journal of Machine Learning Research}, 13:\penalty0 1393--1434,
  2012.

\bibitem[Spearman(1904)]{spearman1904}
Charles Spearman.
\newblock The proof and measurement of association between two things.
\newblock \emph{The American Journal of Psychology}, 15\penalty0 (1):\penalty0
  72--101, 1904.
\newblock \doi{10.2307/1412159}.

\bibitem[Sun et~al.(2024)Sun, Chen, Kolter, and Liu]{sun2024}
Mingjie Sun, Xinlei Chen, J.~Zico Kolter, and Zhuang Liu.
\newblock Massive activations in large language models.
\newblock In \emph{First Conference on Language Modeling}, 2024.

\bibitem[{The mathlib Community}(2020)]{mathlib2020}
{The mathlib Community}.
\newblock The {L}ean mathematical library.
\newblock In \emph{Proceedings of the 9th {ACM} {SIGPLAN} International
  Conference on Certified Programs and Proofs}, pages 367--381, 2020.
\newblock \doi{10.1145/3372885.3373824}.

\bibitem[Wang et~al.(2020)Wang, Wei, Dong, Bao, Yang, and Zhou]{wang2020minilm}
Wenhui Wang, Furu Wei, Li~Dong, Hangbo Bao, Nan Yang, and Ming Zhou.
\newblock {MiniLM}: Deep self-attention distillation for task-agnostic
  compression of pre-trained transformers.
\newblock In \emph{Advances in Neural Information Processing Systems},
  volume~33, 2020.

\bibitem[Wu and Khosla(2026)]{wu2026khosla}
Jialin Wu and Meenakshi Khosla.
\newblock Scale, drivers, and limits of representational alignment across large
  language models.
\newblock arXiv:2610.14476, 2026.

\bibitem[Wu et~al.(2025)Wu, Yu, Yogatama, Lu, and Kim]{wu2025semantic}
Zhaofeng Wu, Xinyan~Velocity Yu, Dani Yogatama, Jiasen Lu, and Yoon Kim.
\newblock The semantic hub hypothesis: Language models share semantic
  representations across languages and modalities.
\newblock In \emph{International Conference on Learning Representations}, 2025.

\bibitem[Xiao et~al.(2024)Xiao, Liu, Zhang, Muennighoff, Lian, and
  Nie]{xiao2024cpack}
Shitao Xiao, Zheng Liu, Peitian Zhang, Niklas Muennighoff, Defu Lian, and
  Jian-Yun Nie.
\newblock {C-Pack}: Packed resources for general {C}hinese embeddings.
\newblock In \emph{Proceedings of the 47th International {ACM} {SIGIR}
  Conference on Research and Development in Information Retrieval}, pages
  641--649, 2024.
\newblock \doi{10.1145/3626772.3657878}.

\bibitem[Xue et~al.(2022)Xue, Barua, Constant, Al-Rfou, Narang, Kale, Roberts,
  and Raffel]{xue2022byt5}
Linting Xue, Aditya Barua, Noah Constant, Rami Al-Rfou, Sharan Narang, Mihir
  Kale, Adam Roberts, and Colin Raffel.
\newblock {ByT5}: Towards a token-free future with pre-trained byte-to-byte
  models.
\newblock \emph{Transactions of the Association for Computational Linguistics},
  10:\penalty0 291--306, 2022.
\newblock \doi{10.1162/tacl_a_00461}.

\bibitem[Yang et~al.(2024)Yang, Zhang, Hui, Gao, Yu, et~al.]{yang2024math}
An~Yang, Beichen Zhang, Binyuan Hui, Bofei Gao, Bowen Yu, et~al.
\newblock {Qwen2.5-Math} technical report: Toward mathematical expert model via
  self-improvement.
\newblock arXiv:2409.12122, 2024.

\bibitem[Yang et~al.(2023)Yang, Swope, Gu, Chalamala, Song, Yu, Godil, Prenger,
  and Anandkumar]{yang2023leandojo}
Kaiyu Yang, Aidan~M. Swope, Alex Gu, Rahul Chalamala, Peiyang Song, Shixing Yu,
  Saad Godil, Ryan Prenger, and Anima Anandkumar.
\newblock {LeanDojo}: Theorem proving with retrieval-augmented language models.
\newblock In \emph{Advances in Neural Information Processing Systems, Datasets
  and Benchmarks Track}, volume~36, 2023.

\bibitem[Ye et~al.(2026)Ye, Rao, Carlin, et~al.]{ye2026}
Jiaying Ye, Samarth Rao, Leo Carlin, et~al.
\newblock Does my embedding reflect that ${A} = {B}$? {E}valuating mathematical
  equivalence in embedding models.
\newblock arXiv:2606.23959, 2026.

\bibitem[Yuan and Su(2026)]{yuan2026}
Aojie Yuan and Zhiyuan Su.
\newblock Beyond language: Format-agnostic reasoning subspaces in large
  language models.
\newblock arXiv:2605.09496, 2026.

\bibitem[Zhang et~al.(2025)Zhang, Li, Long, Zhang, Lin, et~al.]{zhang2025qwen3}
Yanzhao Zhang, Mingxin Li, Dingkun Long, Xin Zhang, Huan Lin, et~al.
\newblock {Qwen3} embedding: Advancing text embedding and reranking through
  foundation models.
\newblock arXiv:2506.05176, 2025.

\bibitem[Zhou et~al.(2026)Zhou, Salhan, Arnett, and Korhonen]{zhou2026}
Ej~Zhou, Suchir Salhan, Catherine Arnett, and Anna Korhonen.
\newblock Cross-lingual alignment without joint training: Do monolingual
  language models converge on universal representations?
\newblock In \emph{Proceedings of the 2026 Conference on Empirical Methods in
  Natural Language Processing}, pages 21811--21837, 2026.
\newblock \doi{10.18653/2026.emnlp-main.947}.

\end{thebibliography}

\end{document}